\documentclass[sigconf]{acmart}
\usepackage{hyperref}

\makeatletter
\ifdefined\correspondingauthor\else
  
  \pretocmd{\@mkauthors@iii}{}{}{}
  \AtBeginMaketitle{\setcounter{footnote}{1}}
  \g@addto@macro\@titlenotes{\setcounter{footnote}{1}}
\fi
\makeatother

\ifdefined\pdfglyphtounicode
  \pdfglyphtounicode{parenleftbig}{0028 FE01}
  \pdfglyphtounicode{parenrightbig}{0029 FE01}
  \pdfglyphtounicode{parenleftBig}{0028 FE02}
  \pdfglyphtounicode{parenrightBig}{0029 FE02}
  \pdfglyphtounicode{bracketleftbig}{005B FE01}
  \pdfglyphtounicode{bracketrightbig}{005D FE01}
  \pdfglyphtounicode{braceleftBigg}{007B FE04}
  \pdfglyphtounicode{hatwide}{02C6 FE01}
  \pdfglyphtounicode{summationtext}{2211 FE01}
  \pdfglyphtounicode{summationdisplay}{2211 FE01}
\fi

\usepackage{enumitem}
\usepackage{array,colortbl,multirow,makecell}
\usepackage{algorithm,algpseudocode,listings}
\newtheorem{assumption}{Assumption}

\definecolor{GroupGray}{gray}{0.88}
\definecolor{OursBlue}{RGB}{232,241,252}

\newcommand{\groupname}[1]{\textbf{#1}}
\newcommand{\stat}[2]{#1{\scriptsize$\pm$#2}}
\newcommand{\bstat}[2]{\textbf{#1{\scriptsize$\pm$#2}}}
\newcommand{\ustat}[2]{\underline{#1{\scriptsize$\pm$#2}}}

\newcommand{\grouprow}[1]{%
  \multicolumn{11}{@{}>{\columncolor{GroupGray}}c@{}}{%
    \rule{0pt}{2.25ex}\textbf{#1}\rule[-0.75ex]{0pt}{0pt}%
  }\\
}

\AtBeginDocument{%
  }

\copyrightyear{2027}
\acmYear{2027}
\setcopyright{cc}
\setcctype{by-nc-nd}
\acmConference[KDD '27]{Proceedings of the 33rd ACM SIGKDD Conference on Knowledge Discovery and Data Mining V.1}{August 01--05, 2027}{San Jose, CA, USA}
\acmBooktitle{Proceedings of the 33rd ACM SIGKDD Conference on Knowledge Discovery and Data Mining V.1 (KDD '27), August 01--05, 2027, San Jose, CA, USA}
\acmDOI{10.1145/3862868.3871636}
\acmISBN{979-8-4007-3134-1/2027/08}

\begin{document}

\title{Causality-Guided Proactive Research Agents for Personalized Medication Recommendation}

\author{Xiaoyan Zhao}
\affiliation{%
  \institution{National University of Singapore}
  \country{Singapore, Singapore}
}
\email{xyzhao@nus.edu.sg}

\author{Xiang Li}
\affiliation{%
  \institution{Peking University}
  \city{Beijing}
  \country{China}
}
\email{lilixiang222@gmail.com}

\author{Zipeng Zhan}
\affiliation{%
  \institution{Peking University}
  \city{Beijing}
  \country{China}
}
\email{zzp03@stu.pku.edu.cn}

\author{Chunyuan Zheng}
\affiliation{%
  \institution{Peking University}
  \city{Beijing}
  \country{China}
}
\email{cyzheng@stu.pku.edu.cn}

\author{Yang Zhang}
\authornote{Yang Zhang and Haoxuan Li are corresponding authors.}
\affiliation{%
  \institution{National University of Singapore}
  \country{Singapore, Singapore}
}
\email{zyang1580@gmail.com}

\author{Weihao Liu}
\affiliation{%
  \institution{Renmin University of China}
  \city{Beijing}
  \country{China}
}
\email{weihaoliu@ruc.edu.cn}

\author{Haoxuan Li}
\authornotemark[2]
\affiliation{%
  \institution{Peking University}
  \city{Beijing}
  \country{China}
}
\email{hxli@pku.edu.cn}

\author{Tat-Seng Chua}
\affiliation{%
  \institution{National University of Singapore}
  \country{Singapore, Singapore}
}
\email{dcscts@nus.edu.sg}

\renewcommand{\shortauthors}{X. Zhao et al.}

\begin{abstract}
Medication recommendation aims to support accurate, safe, and personalized prescribing from electronic health records (EHRs).
Existing retrieval-augmented methods retrieve external evidence based on semantic relevance rather than its utility for medication decisions. As a result, clinically relevant evidence is often insufficient to distinguish among competing medications or resolve patient-specific uncertainty, limiting personalized decision-making. We therefore reformulate the task as a \textit{proactive deep-research process} and propose \textit{\textbf{MedDR}}, which plans patient-specific research objectives, iteratively acquires decision-oriented evidence, and generates evidence-grounded recommendations under drug–drug interaction (DDI) constraints. To train effective evidence acquisition, we introduce a necessity- and sufficiency-guided step-wise reward that measures the counterfactual contribution of each research step to the final medication decision and optimizes the research process with GRPO.
Experiments on MIMIC-III and MIMIC-IV across four representative base recommenders demonstrate that MedDR consistently improves recommendation quality, maintains competitive medication safety, and produces evidence-grounded recommendations for personalized medication decisions.
Our code is available at \url{https://github.com/lixiang-222/MedDR}.

\end{abstract}



\maketitle

\section{Introduction}

\begin{figure*}
    \centering
    \includegraphics[width=0.9 \linewidth]{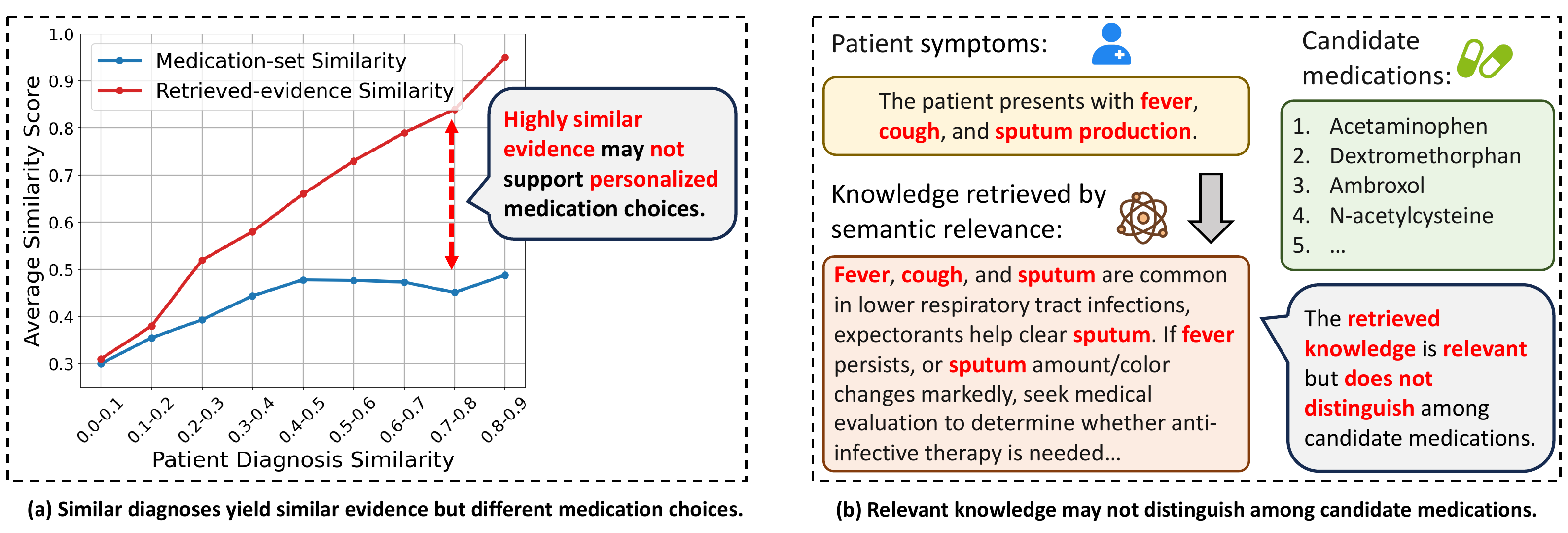}
    \caption{Limitations of relevance-based retrieval for personalized medication recommendation. (a) Patients with similar diagnoses receive highly similar evidence, although their medication choices remain substantially different. (b) Retrieved knowledge may be relevant yet insufficient to distinguish among candidate medications.}
    \label{fig:motivation}
\end{figure*}

Prescribing is one of the most consequential and error-prone decisions in clinical care, particularly for older, multimorbid, and critically ill patients who often receive multiple medications concurrently \cite{bakker2022heterogeneity,bakker2024effect}. For these patients, disease-specific guidelines may yield conflicting recommendations, while rule-based decision support typically detects predefined medication risks without fully accounting for patient-specific context. These limitations motivate personalized medication recommendation, which aims to generate accurate and safe personalized regimens from electronic health records \cite{article}. The task is inherently personalized because patients with similar diagnoses may require different treatments~\cite{wu2025responders,li2023noharm}, combinatorial and safety-critical~\cite{li2023adrnet} because efficacy, contraindications, and drug interactions must be considered jointly, and evidence-dependent because clinicians need verifiable patient-specific evidence to support or exclude each medication \cite{article,10.1609/aaai.v33i01.33011126}.

As in user modeling~\cite{li2026activity,lyu2026denoising} and recommendation from partial feedback~\cite{zheng2026conformal,xiao2026debiased,li2026subsidies,li2023stabledr}, early studies framed medication recommendation as a data-driven prediction problem, using collaborative filtering and neural recommenders to learn patient, disease, and medication associations from EHRs \cite{10.1609/aaai.v33i01.33011126,ijcai2021p514,kim2024vita}. Although effective at estimating medication probabilities, these methods rely largely on statistical associations in limited clinical data and provide little justification for individual decisions \cite{QIAO2026104991}. Large language models (LLMs) offer broad medical knowledge and strong reasoning capabilities \cite{inclusionmed2026inclusionmed,singhal2023large,chen2025huatuogpt}. Existing work either fine-tunes LLMs on clinical data~\cite{fan2026fine}, which is costly and offers limited knowledge provenance, or combines them with neural recommenders that provide patient-conditioned medication priors~\cite{lv2026awaken}. However, neither approach specifies which external evidence supports a medication decision or how that evidence should be acquired. Retrieval augmentation therefore offers a promising direction by introducing traceable external evidence at inference time \cite{sohn2025rationale,xu2024ram,liang2025rgar}.

However, evidence acquisition in existing retrieval-augmented systems is typically fixed and similarity-driven. These methods construct queries from patient records and retrieve top-ranked documents or knowledge graph subgraphs for LLM reasoning~\cite{xu2024ram,jiang2025reasoning,zhao2025medrag}. This design is limited in both what it retrieves and how it retrieves it. Semantic relevance does not imply decision utility, as retrieval may favor information broadly related to the patient or candidate medication while missing the patient-specific evidence needed to support, exclude, or distinguish a drug. Moreover, queries are often fixed before retrieval begins and cannot adapt as newly acquired evidence reveals contraindications, organ-function constraints, drug interactions, or other unresolved factors. These limitations directly undermine personalized medication decisions. As shown in Figure~\ref{fig:motivation}(a), patients in MIMIC-III with diagnosis similarity between 80\% and 90\% receive evidence with similarity as high as 95\%, although their prescriptions overlap by less than 50\%. Figure~\ref{fig:motivation}(b) further illustrates that clinically relevant knowledge may still be insufficient to distinguish among candidate medications. Simply retrieving more evidence or querying each candidate separately therefore does not resolve the problem. Medication recommendation instead requires an adaptive, decision-oriented process that prioritizes evidence according to its ability to support, exclude, or compare candidate medications and revises subsequent queries as the remaining uncertainty becomes clearer.

We therefore move beyond passive retrieval and reformulate personalized medication recommendation as a proactive deep-research process that first determines what must be investigated and then acquires the necessary evidence. To this end, we propose \textit{\textbf{MedDR}}, a multi-agent framework in which a Planner, a Questioner, a Retriever, and a Reporter jointly carry out this process. The Planner identifies patient-specific research objectives by contrasting the current patient with similar cases, determining which patient differences may affect uncertain candidate medications, and prioritizing unresolved clinical factors. The Questioner translates each objective into a concrete clinical query, while the Retriever gathers evidence from external medical knowledge sources. Based on the accumulated evidence, the Questioner adapts subsequent queries and progressively resolves the remaining uncertainty until each research objective is resolved. Finally, the Reporter updates the decision for each uncertain medication under DDI constraints and produces the key evidence supporting that decision.

The key learning challenge in MedDR is to train the Questioner to acquire decision-critical evidence. Although frozen pretrained models can support planning, retrieval, and reporting, they do not inherently know which questions are most likely to resolve an uncertain medication decision. We therefore optimize only the Questioner. The trajectory-level outcome reward evaluates whether the overall research process produces an accurate and safe recommendation, but cannot attribute credit to individual questions. To provide finer-grained supervision, we measure the counterfactual contribution of each question-evidence step to the final decision, inspired by the probability of necessity and sufficiency framework ~\cite{pearl1999probabilities,yu2025causal} and by the success of causal effects as learning signals for LLMs~\cite{zhao2026nextquill,zhang2024causality,zhang2023leveraging}. Specifically, we compare the Reporter’s decision using the complete trajectory with its decision after replacing each question-evidence step. A step receives a higher reward when removing its retrieved evidence causes a correct decision to fail, whereas topically relevant but decision-inert evidence receives little or no reward. We use these causality-guided signals as step-wise Group Relative Policy Optimization (GRPO)~\cite{shao2024deepseekmath} process rewards, enabling learning evidence-acquisition strategies that directly improve medication decisions.

The main contributions are:
\vspace{-2pt}
\begin{itemize}[leftmargin=*]
    \item We reformulate retrieval-augmented medication recommendation from passive retrieval into a proactive deep-research process organized around a \emph{plan--ask--search--report} pipeline that identifies uncertain medications, adaptively acquires patient-specific evidence, and refines decisions under DDI constraints.

    \item We introduce a causality-guided step-wise GRPO reward that measures each evidence item's counterfactual contribution, training the Questioner to seek decision-changing rather than merely relevant evidence.

    \item  MedDR produces evidence-grounded decisions for individual medications. Across four base recommenders on two datasets, it consistently improves recommendation quality.
\end{itemize}

\section{Related Work}
LLMs are increasingly personalized to individual users~\cite{qiu2026grasp,wang2026pttt,liu2025survey,liu2026perfit}, deployed as agents that plan before acting~\cite{zhao2024pacar,zhao2025rso}, and optimized with reinforcement learning~\cite{zhang2026latentr3,shen2026slim}. Medication recommendation aims to generate personalized and safe drug combinations from EHRs \cite{article,li2024stratmed,li2024causalmed}. Early methods treated the task as multi-label prediction, while later deep recommenders modeled longitudinal histories and medication dependencies through sequence learning, attention, and memory networks \cite{10.1145/3097983.3098109,3157382.3157490,10.1145/3485447.3511936,li2025crossmed}. Subsequent work incorporated DDI graphs, molecular structures, and contraindication knowledge to improve safety and representation quality \cite{ijcai2021p514,10.1145/3543507.3583872,10.1145/3746027.3755265,QIAO2026104991}. However, these models remain largely driven by statistical patterns in limited clinical data, restricting their access to external knowledge and interpretability \cite{article}.

LLMs provide broad medical knowledge and strong reasoning capabilities~\cite{singhal2023large,wu2025medreason,yun2025medprm}, motivating both general medical models and task-specific adaptation for clinical prediction and medication generation \cite{ben2024cpllm,garcia2025aloe,fan2026fine}. Yet they are optimized for token generation rather than patient-conditioned medication decisions, making them prone to hallucination and overprescription, while clinical adaptation requires substantial data and computation \cite{zhao2025addressing,garcia2025aloe}. Recent methods therefore combine deep EHR modeling with retrieval-augmented LLM reasoning, using similar patients, clinical documents, or medical knowledge graphs as external evidence \cite{xu2024ram,jiang2025reasoning,lv2026awaken}. However, evidence acquisition remains largely relevance-driven and often returns generic or homogeneous knowledge. How to actively acquire patient-specific evidence that can support, exclude, or compare candidate medications remains underexplored.

\begin{figure*}[t]
    \centering
    \includegraphics[width= \linewidth]{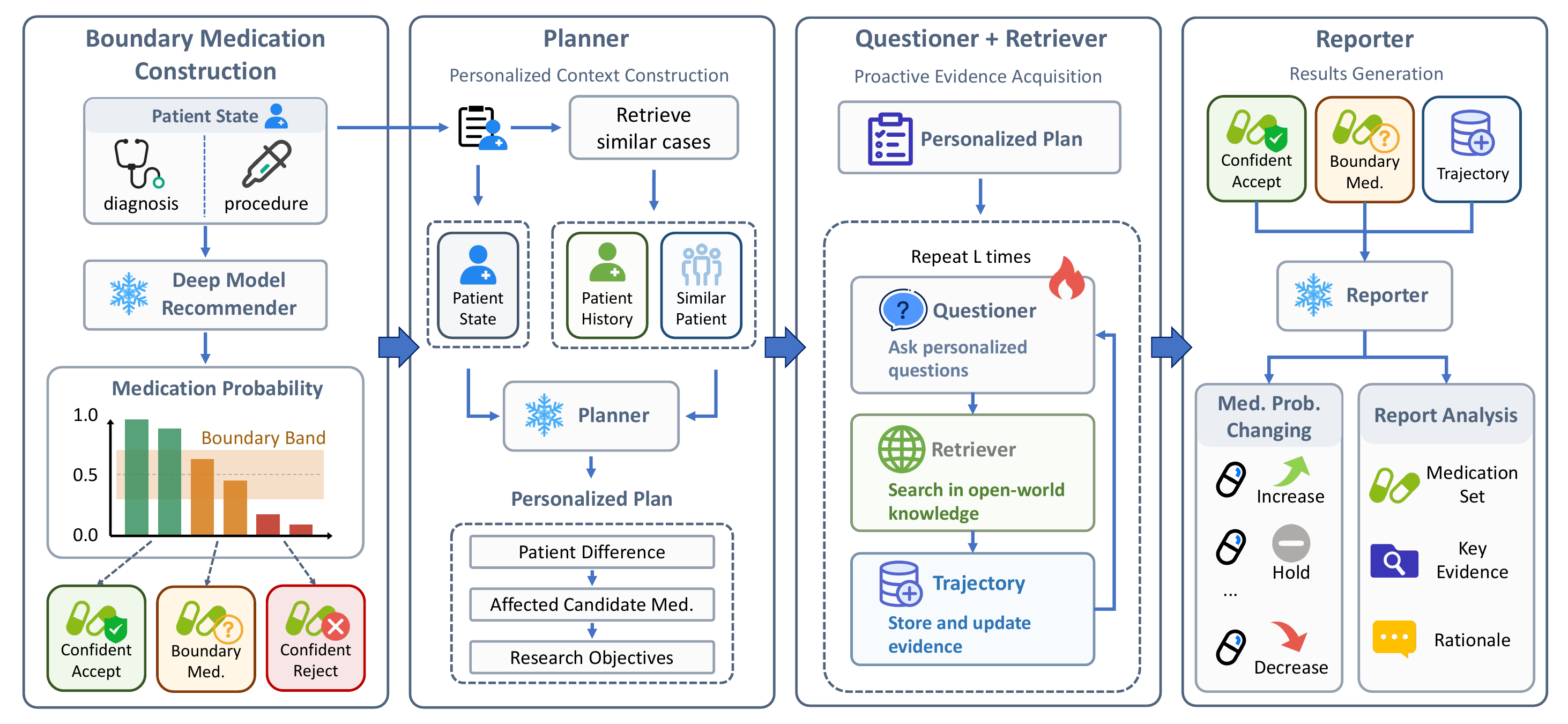}
    \caption{Overview of MedDR. Guided by a personalized plan, the Questioner iteratively seeks decision-critical evidence to refine boundary-medication decisions.}
    \label{fig:method}
\end{figure*}
\section{Preliminaries}
\subsection{Problem Setup}
We follow the established multi-label formulation of medication
recommendation~\cite{ijcai2021p514,lv2026awaken} and introduce only the notation required by our method.  Let
\(\mathcal{D}\), \(\mathcal{P}\), and \(\mathcal{M}\) be the diagnosis,
procedure, and medication vocabularies.
For the $t$-th visit of the $i$-th patient, we have
\(v_{i,t}=(D_{i,t},P_{i,t},M_{i,t})\), where
$D_{i,t} \in \{0,1\}^{|\mathcal D|}$,
$P_{i,t} \in \{0,1\}^{|\mathcal P|}$, and
$M_{i,t} \in \{0,1\}^{|\mathcal M|}$
are binary vectors of diagnoses, procedures, and medications, respectively. The $k$-th entry of \(D_{i,t}\) is denoted as \(d_{i,t,k}\), where \(d_{i,t,k}=1\) indicates that the $k$-th diagnosis is present in this visit, and \(p_{i,t,k}\) and \(m_{i,t,k}\) are defined analogously.

Safety is
measured with a fixed DDI matrix \(A_{\mathrm{DDI}}\), where
\(A_{\mathrm{DDI}}[a,b]=1\) indicates a known adverse interaction~\cite{ijcai2021p514,10.1145/3543507.3583872}. The DDI rate of medication vector ${M}$ is defined as:
\[
\mathrm{DDI}(M)=
\frac{\sum_{a<b}A_{\mathrm{DDI}}[a,b]m_a m_b}
{\sum_{a<b} m_a m_b} .
\]

Our goal is to provide an accurate and safe recommendation of the combination of medications \(\hat{M}_{i,t}\) for the \(t\)-th visit of $i$-th patient, given the information \(X_{i,t}=(D_{i,t},P_{i,t})\), $\forall i,t$.

\subsection{Boundary Medication Construction}

Prior work~\cite{lv2026awaken} has shown that medications with predicted probabilities close to 0 or 1 (confident medication) generally yield more accurate recommendations. In contrast, medications whose predicted probabilities lie near the decision threshold (boundary medication) are more prone to misclassification and therefore require further processing with knowledge introduced by large language models.
Based on this insight, we employ a pretrained deep learning model to identify the boundary medication set that requires further investigation. Our deep research then focuses primarily on this subset.

Given the diagnoses and procedures information \(X_{i,t}=(D_{i,t},P_{i,t})\), deep learning model $f_{\mathrm{deep}}$ directly outputs:
\begin{equation}
y^{\mathrm{deep}}_{i,t}=f_{\mathrm{deep}}(X_{i,t})
\in[0,1]^{|\mathcal M|}.
\end{equation}

With decision threshold \(\delta\) and boundary half-width \(\varepsilon\), the
medication vocabulary is partitioned into:
\begin{equation}
\mathcal M^{\mathrm{bound}}_{i,t}
=\{m_j:|y^{\mathrm{deep}}_{i,t,j}-\delta|\leq\varepsilon\},\quad
\mathcal M^{\mathrm{conf}}_{i,t}
=\mathcal M\setminus\mathcal M^{\mathrm{bound}}_{i,t}.
\end{equation}

Only medications in \(\mathcal M^{\mathrm{bound}}_{i,t}\) require additional
research to correct their probabilities.  For every
\(m_j\in\mathcal M^{\mathrm{conf}}_{i,t}\), the final decision remains
\(\hat m_{i,t,j}=\mathbb I[y^{\mathrm{deep}}_{i,t,j}\geq\delta]\).

\section{Method}

\subsection{The MedDR Framework}
\label{sec:deep_research}
As shown in Figure ~\ref{fig:method}, our framework consists of four components:
\textbf{1. Planner:} builds personalized research objectives based on patient history and similar-patient differences;
\textbf{2. Questioner:} asks questions based on the personalized research objectives;
\textbf{3. Retriever:} retrieves evidence from open-world knowledge;
\textbf{4. Reporter:} revises boundary probabilities and explains the final medication set.

\subsubsection{Planner (Personalized Context Construction)}

Personalized context construction aims to model the differences~\cite{qiu2025dpl} between the target patient and other clinically similar patients. We measure the similarity between the visit \(v_{i,t}\) and a visit $v$ of another patient using the Jaccard similarity of their diagnosis sets:
\begin{equation}
J(v_{i,t},v_{\ell,t'})
=
\frac{|D_{i,t}\cap D_{\ell,t'}|}
{|D_{i,t}\cup D_{\ell,t'}|}.
\end{equation}

For each patient \(u_\ell \neq u_i\), we retain the visit with the highest
Jaccard similarity, rank the patients according to this score, and collect
the retained visits of the top \(K\) patients as \(N_{i,t}\).

The Planner \(f_{\mathrm{plan}}\) receives the  visit \(X_{i,t}\), the longitudinal history \(H_{i,t}=\{v_{i,1},\ldots,v_{i,t-1}\}\) , the similar-patient visits \(N_{i,t}\), the DDI matrix \(A_{\mathrm{DDI}}\), and the boundary medications \(\mathcal M^{\mathrm{bound}}_{i,t}\) with their corresponding probabilities \(y^{\mathrm{deep}}_{i,t,\mathrm{bound}}\). The Planner organizes inputs into a personalized research plan:
\begin{equation}
\begin{aligned}
\mathcal G_{i,t} &= \{(\Delta_h,\mathcal M_h,o_h)\}_{h=1}^{L_i} \\
&= f_{\mathrm{plan}}\!\left(
X_{i,t},
H_{i,t},
N_{i,t}, A_{\mathrm{DDI}},
\mathcal M^{\mathrm{bound}}_{i,t},
y^{\mathrm{deep}}_{i,t,\mathrm{bound}}
\right),
\end{aligned}
\end{equation}
where \(\Delta_h\) denotes a patient-specific difference derived from the longitudinal history and comparison with similar patients; \(\mathcal M_h\subseteq\mathcal M^{\mathrm{bound}}_{i,t}\) denotes the subset of boundary medications potentially affected by this difference; and \(o_h\) denotes the corresponding research objective specifying an unresolved clinical problem that requires further investigation. The total number of research objectives \(L_i\) for patient \(u_i\) is upper-bounded by \(L\), and \(L_i\) determines the number of question-retrieval loop iterations.

\subsubsection{Proactive Evidence Acquisition (Questioner + Retriever)}
Existing evidence acquisition faces two limitations: passive retrieval based on fixed question struggles to resolve patient-specific problems, and a closed knowledge base restricts the coverage of available medical evidence. MedDR therefore shifts from passive retrieval to proactive question generation and retrieval from open-world medical knowledge sources.

Let \(\mathcal C_{i,t}=(X_{i,t},H_{i,t},N_{i,t},A_{\mathrm{DDI}},\mathcal M^{\mathrm{bound}}_{i,t},y^{\mathrm{deep}}_{i,t,\mathrm{bound}},\mathcal G_{i,t})\) denote the personalized context provided to the Questioner, and let \(\mathcal E_0=()\) denote the initially empty trajectory. At round \(r\in\{1,\ldots,L_i\}\), the Questioner generates a question conditioned on the personalized context and the evidence collected in previous rounds:
\begin{equation}
q_r\sim\pi_{\mathrm{q},\theta}\!\left(\cdot\mid\mathcal C_{i,t},\mathcal E_{r-1}\right).
\end{equation}

The Retriever \(f_{\mathrm{ret}}\) then searches open-world medical sources and returns the corresponding evidence \(e_r\):
\begin{equation}
e_r=f_{\mathrm{ret}}(q_r;\Omega_{\mathrm{open}}),\qquad s_r=(q_r,e_r),\qquad \mathcal E_r=\mathcal E_{r-1}\oplus s_r,
\end{equation}
where \(\Omega_{\mathrm{open}}\) denotes the open-world knowledge sources and \(\oplus\) denotes appending a new question-evidence step $s_r$ to the trajectory. The whole trajectory \(\mathcal E_r\) is returned to the Questioner to guide the generation of \(q_{r+1}\), and the process continues for \(L_i\) rounds.

\begin{figure*}[t]
    \centering
    \includegraphics[width= \linewidth]{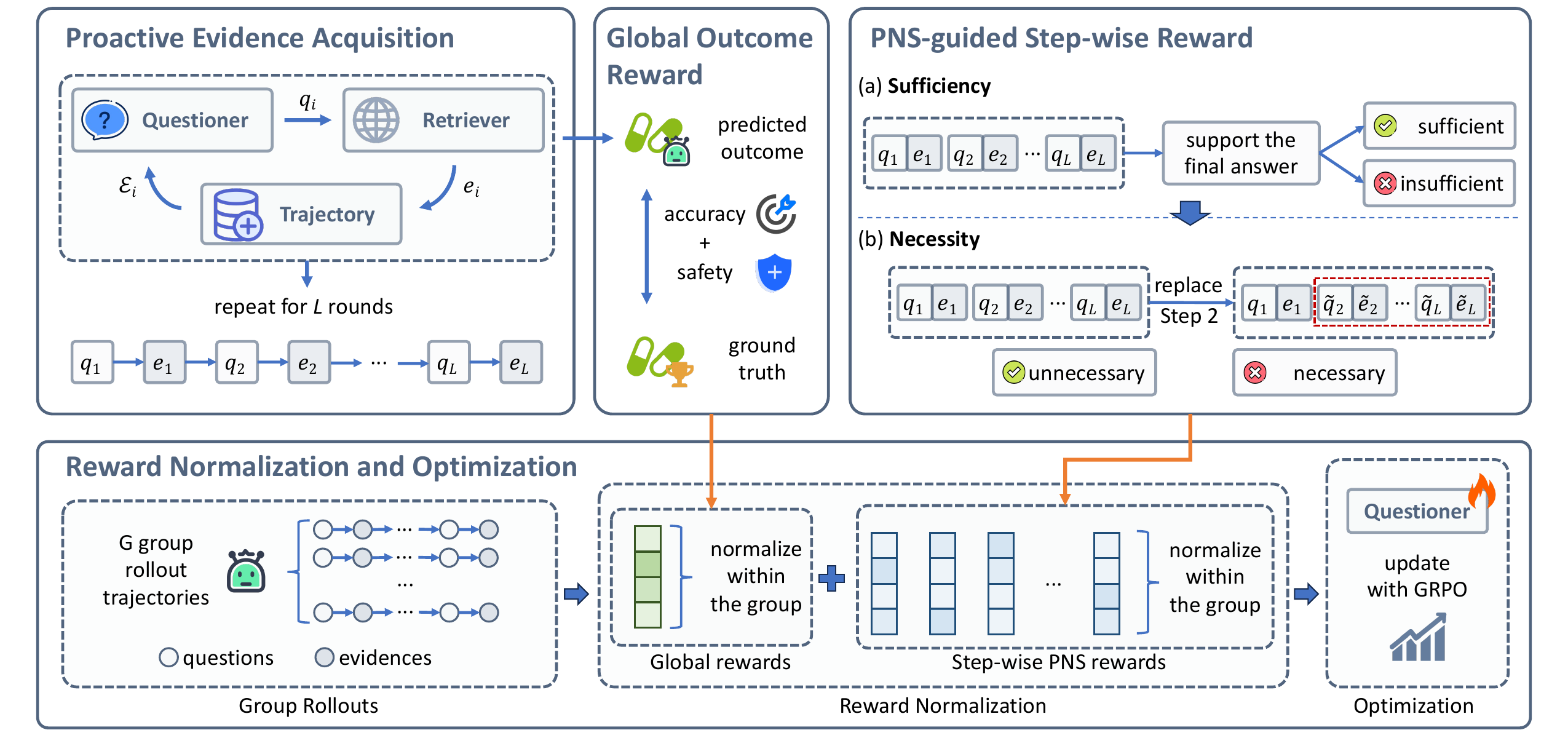}
    \caption{Overview of the causality-guided optimization framework. Global outcome and PNS-guided step-wise rewards are group-normalized across proactive-research trajectories and combined to optimize the Questioner.}
    \label{fig:method2}
\end{figure*}
\subsubsection{Reporter (Results Generation)}

The Reporter \(f_{\mathrm{rep}}\) first refines the probabilities of the boundary medications based on the personalized research plan, accumulated evidence, and DDI constraints. For each boundary medication, it jointly produces an updated probability, the key evidence supporting the update, and a patient-specific rationale:
\begin{equation}
\left(
y^{\mathrm{rep}}_{i,t,\mathrm{bound}},
\mathcal A_{i,t}
\right)
=
f_{\mathrm{rep}}\!\left(\mathcal{C}_{i,t},
\mathcal E_{L_i}
\right),
\end{equation}
where
\(\mathcal A_{i,t}=\{(e^{\mathrm{key}}_{i,t,j},a_{i,t,j}):m_j\in\mathcal M^{\mathrm{bound}}_{i,t}\}\),
\(e^{\mathrm{key}}_{i,t,j}\) denotes the key evidence supporting the refinement of medication \(m_j\), and \(a_{i,t,j}\) denotes the corresponding patient-specific rationale.

The refined boundary-medication probabilities are then combined with the unchanged probabilities of the confident medications to obtain the final probability vector:
\begin{equation}
y_{i,t,j}
=
\begin{cases}
y^{\mathrm{rep}}_{i,t,j}, & m_j\in\mathcal M^{\mathrm{bound}}_{i,t},\\
y^{\mathrm{deep}}_{i,t,j}, & m_j\in\mathcal M^{\mathrm{conf}}_{i,t},
\end{cases}
\qquad
y_{i,t}=(y_{i,t,j})_{j=1}^{|\mathcal M|}.
\end{equation}

The final medication decisions and medication set are obtained by thresholding:
\begin{equation}
\hat m_{i,t,j}=\mathbb I[y_{i,t,j}\geq\delta],
\qquad
\hat M_{i,t}=(\hat m_{i,t,j})_{j=1}^{|\mathcal M|}.
\end{equation}

Therefore, the Reporter produces three types of outputs: the final recommended medication set \(\hat M_{i,t}\), the key evidence \(e^{\mathrm{key}}_{i,t,j}\) and the rationale \(a_{i,t,j}\) for each boundary medication.

\subsection{Causality-Guided Optimization}

For patient \(u_i\), we denote the complete exploration trajectory by \(\mathcal E_{L_i}=(s_1,\ldots,s_{L_i})\), where \(s_r=(q_r,e_r)\) records the question and retrieved evidence at round \(r\). An effective evidence-acquisition policy should satisfy two requirements: it can support producing an accurate and safe medication recommendation, and each generated question should make a meaningful contribution to the final decision. Existing reward modeling methods can evaluate the overall contribution of the entire trajectory \(\mathcal E_{L_i}\), but cannot identify the specific contribution of an individual step \(s_r\). Therefore, as illustrated in Fig.~\ref{fig:method2}, we take a causal perspective and introduce a step-wise reward based on the Probability of Necessity and Sufficiency (PNS)~\cite{pearl1999probabilities}. This step-wise reward is combined with the global outcome reward to construct the final advantage, which is then used to optimize the Questioner parameters through GRPO~\cite{shao2024deepseekmath}.

\subsubsection{Global Outcome Reward}

The global outcome reward evaluates whether the complete exploration trajectory produces accurate and safe boundary-medication decisions:
\begin{equation}
R_{\mathrm{glb}}
=
-\mathrm{BCE}\!\left(
y^{\mathrm{rep}}_{i,t,\mathrm{bound}},
M_{i,t,\mathrm{bound}}
\right)
-\lambda_{\mathrm{ddi}}\,
\mathrm{DDI}\!\left(\hat M_{i,t}\right),
\end{equation}
where \(M_{i,t,\mathrm{bound}}\) denotes the ground-truth binary subvector corresponding to the boundary medications $M^{\mathrm{bound}}_{i,t}$, and \(\lambda_{\mathrm{ddi}}>0\) controls the safety penalty.

\vspace{-3pt}
\subsubsection{PNS-guided Step-wise Reward}
\label{method:pnsReward}
Intuitively, necessity and sufficiency answer the following questions:
\begin{itemize}[leftmargin=*,nosep]
    \item \textbf{Sufficiency:} Can the collected trajectory \(\mathcal E_{L_i}=(s_1,\ldots,s_{L_i})\) produce a correct decision for boundary medication? If so, the complete trajectory $\mathcal E_{L_i}$ is sufficient.
    \item \textbf{Necessity:} Given that the complete trajectory produces a correct decision, would replacing step \(s_r\) with an intervened step \(\tilde{s}_r\) make the resulting decision incorrect? If so, the step  \(s_r\) is necessary.
\end{itemize}

To obtain a more fine-grained reward, we apply this criterion separately to each boundary medication. Specifically, we define:
\begin{equation}
Y_j(\mathcal E_{L_i})
=
\mathbb I\!\left[
\mathbb I\!\left[
f_{\mathrm{rep},j}\!\left(\mathcal C_{i,t},\mathcal E_{L_i}\right)
\geq \delta
\right]
= m_{i,t,j}
\right],
\end{equation}
where $m_{i,t,j}$ is the ground-truth label of medication $m_j$. If \(Y_j(\mathcal E_{L_i})=0\), the trajectory does not satisfy the sufficiency condition for medication \(m_j\), and necessity is therefore not evaluated. If \(Y_j(\mathcal E_{L_i})=1\), the trajectory is regarded as sufficient for \(m_j\), and we further evaluate the necessity of each step \(s_r\).

To construct the intervened step \(\tilde{s}_r\), we intervene on the Questioner at round \(r\) to generate an intervened question \(\tilde{q}_r\). We employ one of the following two intervention strategies, and the results are shown in Subsection~\ref{exp:efficiency}:
\begin{itemize}[leftmargin=*,nosep]
    \item \textbf{Remove personalized information (RM):} Remove the personalized plan and provide a general research objective related to the patient, thereby generating a less personalized question.
    \item \textbf{Add toxic prompt (TOX):} Remove the personalized plan and provide a research objective derived from another patient, thereby generating a relatively irrelevant question.
\end{itemize}

For the steps before round \(r\), the original trajectory remains unchanged. For the step at round \(r\), the Questioner is directly intervened upon to generate the counterfactual question \(\tilde q_r\), and the Retriever returns the corresponding evidence \(\tilde e_r\), forming \(\tilde s_r=(\tilde q_r,\tilde e_r)\). For the steps after round \(r\), the trajectory is regenerated without any additional direct intervention, ultimately yielding the intervened trajectory $\tilde{\mathcal E}^r_{L_i}:(s_1,\ldots,s_{r-1},
\tilde s_r,\tilde s_{r+1},\ldots,\tilde s_{L_i})$.
Step \(s_r\) is regarded as necessary and sufficient for the decision on \(m_j\) when $Y_j(\mathcal E_{L_i})=1$ and $Y_j(\tilde{\mathcal E}^r_{L_i})=0$.
We define the probability of necessity and sufficiency ~\cite{pearl1999probabilities} as:
\begin{equation}
\mathrm{PNS}_{r,j}
\triangleq
\text{Pr}\left(
Y_j(\mathcal E_{L_i})=1,
Y_j(\tilde{\mathcal E}^r_{L_i})=0
\mid \mathcal{C}_{i,t}
\right).
\end{equation}

\begin{assumption}[Monotonicity]
\label{ass:pns_monotonicity}
Conditional on personalized context $\mathcal{C}_{i,t}$, replacing the original step \(s_r\) with the intervened step \(\tilde s_r\) and thus obtaining the intervened trajectory $\tilde{\mathcal{E}}_{L_i}^r$ cannot improve the final decision:
\begin{equation}
Y_j(\tilde{\mathcal E}^r_{L_i})\leq Y_j(\mathcal E_{L_i})\text{ }|\text{ }
\mathcal{C}_{i,t}.
\end{equation}
\end{assumption}

\begin{theorem}[{Identification under Step Replacement}]
\label{thm:pns_identification}
For any trajectory $\mathcal{E}'$, let
\begin{equation}
S_{j}(\mathcal{E}')
=
\Pr\!\left(
Y_{j}=1
\mid
\operatorname{do}(\mathcal{E}=\mathcal{E}'),\mathcal{C}_{i,t}
\right).
\end{equation}

Under Assumption~\ref{ass:pns_monotonicity} and conditional exogeneity, we have:
\begin{equation}
\mathrm{PNS}_{r,j}
=
S_{j}(\mathcal{E}_{L_i})-S_{j}(\tilde{\mathcal{E}}_{L_i}^r).
\end{equation}
\end{theorem}

The proof is provided in Appendix~\ref{app:pns_counterfactuals}. Using \(K_{\mathrm{pns}}\)  \textit{Reporter} rollouts, we estimate:
\begin{equation}
\begin{aligned}
\widehat S_{j,K_{\mathrm{pns}}}(\mathcal{E}_{L_i})
&=
\frac{1}{K_{\mathrm{pns}}}\sum_{k=1}^{K_{\mathrm{pns}}}Y_{j}^{(k)}(\mathcal{E}_{L_i}),\\
\widehat S_{j,K_{\mathrm{pns}}}(\tilde{\mathcal{E}}_{L_i}^r)
&=
\frac{1}{K_{\mathrm{pns}}}\sum_{k=1}^{K_{\mathrm{pns}}}Y_{j}^{(k)}(\tilde{\mathcal{E}}_{L_i}^r),
\end{aligned}
\end{equation}
and define the step-wise PNS reward at round \(r\) as:
\begin{equation}
R_{\mathrm{pns},r}
=
\frac{1}{|\mathcal M^{\mathrm{bound}}_{i,t}|}
\sum_{m_j\in\mathcal M^{\mathrm{bound}}_{i,t}}
\left(
\widehat S_{j,K_{\mathrm{pns}}}(\mathcal{E}_{L_i})
-
\widehat S_{j,K_{\mathrm{pns}}}(\tilde{\mathcal{E}}_{L_i}^r)
\right).
\end{equation}

\subsubsection{Reward Normalization and Optimization}

We use GRPO to optimize the Questioner by combining the global reward and the step-wise PNS reward. For each patient \(u_i\), we sample \(G\) exploration trajectories \(\{\mathcal E_{L_i}^{(g)}\}_{g=1}^{G}\), where \(\mathcal E_{L_i}^{(g)}=(s_1^{(g)},\ldots,s_{L_i}^{(g)})\). Then we normalize the global and step-wise rewards separately within the rollout group:
\begin{equation}
r^{(g)}_{\mathrm{glb}}
=
\frac{R^{(g)}_{\mathrm{glb}}-\mu_{\mathrm{glb}}}
{\sigma_{\mathrm{glb}}+\epsilon_0},
\qquad
r^{(g)}_{\mathrm{pns},r}
=
\frac{R^{(g)}_{\mathrm{pns},r}-\mu_{\mathrm{pns},r}}
{\sigma_{\mathrm{pns},r}+\epsilon_0},
\end{equation}
where \((\mu_{\mathrm{glb}},\sigma_{\mathrm{glb}})\) are computed over \(\{R^{(g)}_{\mathrm{glb}}\}_{g=1}^{G}\), and \((\mu_{\mathrm{pns},r},\sigma_{\mathrm{pns},r})\) are computed over \(\{R^{(g)}_{\mathrm{pns},r}\}_{g=1}^{G}\) at round \(r\), and constant \(\epsilon_0>0\) is introduced for numerical stability when standard deviation is close to zero. The advantage assigned to the \(r\)-th Questioner action is:
\begin{equation}
A^{(g)}_r
=
r^{(g)}_{\mathrm{glb}}
+
\beta r^{(g)}_{\mathrm{pns},r},
\end{equation}
where \(\beta\) controls the contribution of the step-wise PNS reward.

For each generated question, we compute the probability ratio between the current Questioner policy and the old policy:
\begin{equation}
\rho^{(g)}_r
=
\frac{
\pi_{\mathrm{q},\theta}\!\left(
q^{(g)}_r
\mid
\mathcal C_{i,t},
\mathcal E^{(g)}_{r-1}
\right)
}{
\pi_{\mathrm{q},\theta_\mathrm{old}}\!\left(
q^{(g)}_r
\mid
\mathcal C_{i,t},
\mathcal E^{(g)}_{r-1}
\right)
},
\qquad
\bar\rho^{(g)}_r
=
\operatorname{clip}\!\left(
\rho^{(g)}_r,
1-\epsilon_c,
1+\epsilon_c
\right),
\end{equation}
where constant \(\epsilon_c>0\) is the clipping coefficient that limits the deviation of the updated Questioner policy from the old policy.

The Questioner is optimized using the following GRPO objective:
\begin{equation}
\mathcal L_{\mathrm{GRPO}}(\theta)
=
-\frac{1}{G L_i}
\sum_{g=1}^{G}
\sum_{r=1}^{L_i}
\min\!\left(
\rho^{(g)}_r A^{(g)}_r,
\bar\rho^{(g)}_r A^{(g)}_r
\right).
\end{equation}
We minimize \(\mathcal L_{\mathrm{GRPO}}(\theta)\) to update the Questioner parameters \(\theta\) while keeping all other components frozen. Algorithm~\ref{alg:training} summarizes the full training procedure.

\begin{algorithm}[h]
\small
\caption{Training with Sufficiency- and Necessity-guided Proactive Knowledge Exploration}
\label{alg:training}
\begin{algorithmic}[1]
\Require Training patient batch $\mathcal{B}$; frozen recommender $f_{\mathrm{deep}}$; frozen Planner $f_{\mathrm{plan}}$; frozen Retriever $f_{\mathrm{ret}}$; frozen Reporter $f_{\mathrm{rep}}$; DDI matrix $A_{\mathrm{DDI}}$
\Require GRPO group size $G$, PNS sample size $K_{\mathrm{pns}}$, DDI penalty weight $\lambda_{\mathrm{ddi}}$, process reward coefficient $\beta$
\Ensure Updated Questioner policy $\pi_{q,\theta}$
\For{each patient visit $u_i \in \mathcal{B}$}
    \State Obtain deep recommendation probabilities $y^{\mathrm{deep}}_{i,t} = f_{\mathrm{deep}}(X_{i,t})$
    \State Partition vocabulary into boundary set $\mathcal{M}^{\mathrm{bound}}_{i,t}$ and confident set $\mathcal{M}^{\mathrm{conf}}_{i,t}$
    \State Extract similar-visit set $N_{i,t}$ and longitudinal history $H_{i,t}$
    \State Run Planner $f_{\mathrm{plan}}$ to construct plan $\mathcal{G}_{i,t}$, obtain research rounds $L_i$, and form context $\mathcal{C}_{i,t}$
    \For{$g=1,\ldots,G$}
        \State Initialize trajectory $\mathcal{E}^{(g)}_0 \gets ()$
        \For{$r=1,\ldots,L_i$}
            \State Sample question $q^{(g)}_r \sim \pi_{q,\theta}(\cdot \mid \mathcal{C}_{i,t}, \mathcal{E}^{(g)}_{r-1})$
            \State Retrieve evidence $e^{(g)}_r = f_{\mathrm{ret}}(q^{(g)}_r; \Omega_{\mathrm{open}})$
            \State Set step $s^{(g)}_r = (q^{(g)}_r, e^{(g)}_r)$ and update $\mathcal{E}^{(g)}_r \gets \mathcal{E}^{(g)}_{r-1} \oplus s^{(g)}_r$
        \EndFor
        \State Revise boundary probabilities $y^{\mathrm{rep},(g)}_{i,t,\mathrm{bound}} = f_{\mathrm{rep}}(\mathcal{C}_{i,t}, \mathcal{E}^{(g)}_{L_i})$ and threshold to obtain $\hat{M}^{(g)}_{i,t}$
        \State Compute global reward $R_{\mathrm{glb}}^{(g)} = -\mathrm{BCE}(y^{\mathrm{rep},(g)}_{i,t,\mathrm{bound}}, M_{i,t,\mathrm{bound}}) - \lambda_{\mathrm{ddi}} \mathrm{DDI}(\hat{M}^{(g)}_{i,t})$
        \For{$r=1,\ldots,L_i$}
            \State Estimate $Y_j(\mathcal{E}^{(g)}_{L_i})$ and counterfactual $Y_j(\tilde{\mathcal{E}}^{r,(g)}_{L_i})$ with $K_{\mathrm{pns}}$ Reporter rollouts
            \State Compute step PNS reward $R_{\mathrm{pns},r}^{(g)}$ over boundary medications via Eq.~(17)
        \EndFor
    \EndFor
    \State Group-normalize $\{R_{\mathrm{glb}}^{(g)}\}_{g=1}^G$ to obtain $\{r_{\mathrm{glb}}^{(g)}\}_{g=1}^G$ via Eq.~(18)
    \State Group-normalize $\{R_{\mathrm{pns},r}^{(g)}\}_{g=1}^G$ at each round $r$ to obtain $\{r_{\mathrm{pns},r}^{(g)}\}_{g=1}^G$ via Eq.~(18)
    \State Form action advantage $A^{(g)}_r = r^{(g)}_{\mathrm{glb}} + \beta r^{(g)}_{\mathrm{pns},r}$ via Eq.~(19)
    \State Update $\theta$ by minimizing $\mathcal{L}_{\mathrm{GRPO}}(\theta)$ via Eq.~(21)
\EndFor
\end{algorithmic}
\end{algorithm}

\section{Experiments}

\begin{table*}[t]
  \centering
  \caption{Overall performance comparison on MIMIC-III and MIMIC-IV (\%). The best and second-best results are shown in \textbf{bold} and \underline{underlined}, respectively. The average is shown in the main font size and the standard deviation in a smaller font. PRAUC is not applicable to LLM-only methods because they output discrete medication decisions.}
  \vspace{-5pt}
  \label{tab:overall_performance}
  \setlength{\tabcolsep}{5pt}
  \setlength{\arrayrulewidth}{0.65pt}
  \setlength{\aboverulesep}{0pt}
  \setlength{\belowrulesep}{0pt}

  \begin{tabular}{@{}lccccc!{\vrule width 0.65pt}ccccc@{}}
    \toprule
    \multirow{2}{*}{Method}
    & \multicolumn{5}{c}{MIMIC-III}
    & \multicolumn{5}{c}{MIMIC-IV} \\
    \cmidrule(lr){2-6}\cmidrule(lr){7-11}
    & Jaccard$\uparrow$ & F1$\uparrow$ & PRAUC$\uparrow$ & DDI$\downarrow$ & \#Med.
    & Jaccard$\uparrow$ & F1$\uparrow$ & PRAUC$\uparrow$ & DDI$\downarrow$ & \#Med. \\
    \midrule

    \grouprow{Machine Learning Methods}
    LR       & \stat{48.45}{0.16} & \stat{64.59}{0.19} & \stat{71.79}{0.12} & \stat{7.94}{0.08} & 16.27 & \stat{43.32}{0.14} & \stat{58.33}{0.17} & \stat{70.83}{0.13} & \stat{7.86}{0.05} & 10.03 \\
    ECC      & \stat{48.13}{0.18} & \stat{64.17}{0.13} & \stat{75.51}{0.17} & \stat{8.28}{0.11} & 15.81 & \stat{41.89}{0.19} & \stat{56.61}{0.12} & \stat{70.19}{0.16} & \stat{7.91}{0.09} & 9.48 \\
    \grouprow{Deep Learning Methods}
    RETAIN   & \stat{48.22}{0.15} & \stat{64.58}{0.17} & \stat{75.44}{0.11} & \stat{8.15}{0.06} & 18.95 & \stat{40.27}{0.13} & \stat{55.83}{0.19} & \stat{66.11}{0.12} & \stat{8.09}{0.08} & 10.93 \\
    LEAP     & \stat{46.28}{0.19} & \stat{63.90}{0.12} & \stat{74.56}{0.18} & \stat{7.56}{0.03} & 18.78 & \stat{40.09}{0.17} & \stat{55.17}{0.11} & \stat{58.80}{0.15} & \stat{7.24}{0.06} & 11.75 \\
    MICRON   & \stat{49.95}{0.11} & \stat{65.92}{0.16} & \stat{75.24}{0.13} & \stat{7.42}{0.09} & 18.64 & \stat{43.64}{0.15} & \stat{58.16}{0.18} & \stat{67.26}{0.12} & \stat{7.19}{0.07} & 13.31 \\
    GAMENet  & \stat{49.14}{0.14} & \stat{65.03}{0.18} & \stat{73.98}{0.12} & \stat{8.01}{0.05} & 24.36 & \stat{43.05}{0.20} & \stat{57.97}{0.13} & \stat{67.54}{0.17} & \stat{7.92}{0.09} & 15.26 \\
    VITA     & \stat{52.76}{0.16} & \stat{67.94}{0.13} & \stat{76.38}{0.11} & \stat{7.46}{0.08} & 20.64 & \stat{47.06}{0.14} & \stat{61.92}{0.12} & \stat{69.85}{0.14} & \stat{7.12}{0.05} & 12.55 \\
    SafeDrug & \stat{50.62}{0.17} & \stat{66.71}{0.11} & \stat{74.96}{0.16} & \stat{6.75}{0.08} & 19.23 & \stat{44.82}{0.18} & \stat{60.06}{0.15} & \stat{68.87}{0.20} & \stat{6.69}{0.04} & 12.38 \\
    MoleRec  & \stat{52.55}{0.13} & \stat{68.00}{0.20} & \stat{77.12}{0.14} & \stat{7.41}{0.07} & 20.78 & \stat{46.23}{0.11} & \stat{61.21}{0.16} & \stat{69.16}{0.19} & \stat{6.93}{0.02} & 12.42 \\
    DEPOT    & \stat{52.92}{0.16} & \stat{68.78}{0.12} & \stat{77.64}{0.19} & \stat{7.32}{0.05} & 20.37 & \stat{46.81}{0.13} & \stat{61.75}{0.20} & \stat{69.98}{0.11} & \stat{6.81}{0.08} & 12.37 \\
    MedAlign & \stat{53.90}{0.18} & \stat{69.16}{0.14} & \stat{78.14}{0.11} & \stat{7.29}{0.04} & 20.43 & \stat{47.94}{0.16} & \stat{62.54}{0.12} & \stat{70.61}{0.15} & \stat{6.74}{0.07} & 11.20 \\
    \midrule

    \grouprow{LLM-only Methods}
    Qwen3-8B & \stat{22.43}{2.05} & \stat{35.83}{2.71} & N/A & \stat{8.67}{0.24} & 35.53 & \stat{17.66}{1.72} & \stat{28.95}{2.83} & N/A & \stat{8.49}{0.18} & 23.81 \\
    LLaMA3.1 & \stat{19.71}{1.96} & \stat{31.70}{1.37} & N/A & \stat{8.83}{0.19} & 46.55 & \stat{14.13}{1.38} & \stat{23.39}{2.09} & N/A & \stat{7.91}{0.21} & 48.75 \\
    Aloe-Beta & \stat{22.33}{1.34} & \stat{35.65}{2.13} & N/A & \stat{8.53}{0.17} & 40.15 & \stat{17.34}{1.41} & \stat{28.46}{1.29} & N/A & \stat{8.26}{0.19} & 29.64 \\
    FLAME & \stat{35.27}{0.89} & \stat{50.76}{0.96} & N/A & \stat{10.18}{0.09} & 17.39 & \stat{27.50}{0.88} & \stat{41.00}{1.14} & N/A & \stat{10.33}{0.16} & 16.29 \\

    \grouprow{LLM-enhanced Deep Learning Methods}
    GiantMed-SD & \stat{53.26}{0.15} & \stat{68.71}{0.19} & \stat{75.50}{0.13} & \ustat{6.52}{0.09} & 18.09 & \stat{48.70}{0.17} & \stat{63.77}{0.14} & \stat{69.25}{0.18} & \stat{6.37}{0.05} & 11.51 \\
    \rowcolor{OursBlue}\textbf{MedDR-SD} & \stat{56.47}{0.15} & \stat{70.53}{0.14} & \stat{77.67}{0.17} & \bstat{5.55}{0.09} & 19.48 & \stat{51.67}{0.14} & \stat{66.92}{0.13} & \stat{70.30}{0.15} & \bstat{4.65}{0.06} & 13.41 \\
    GiantMed-MR & \stat{54.84}{0.12} & \stat{69.97}{0.16} & \stat{77.42}{0.18} & \stat{7.38}{0.07} & 20.25 & \stat{49.52}{0.19} & \stat{64.54}{0.11} & \stat{70.65}{0.15} & \stat{6.74}{0.03} & 12.74 \\
    \rowcolor{OursBlue}\textbf{MedDR-MR} & \stat{58.34}{0.16} & \stat{71.18}{0.19} & \stat{78.71}{0.13} & \stat{7.18}{0.06} & 22.39 & \stat{51.46}{0.17} & \stat{66.12}{0.17} & \stat{71.93}{0.16} & \stat{6.89}{0.06} & 15.17 \\
    GiantMed-DP & \stat{55.96}{0.14} & \stat{70.90}{0.11} & \stat{78.01}{0.15} & \stat{7.26}{0.02} & 19.93 & \stat{50.01}{0.13} & \stat{64.96}{0.15} & \stat{71.46}{0.12} & \stat{6.72}{0.04} & 11.05 \\
    \rowcolor{OursBlue}\textbf{MedDR-DP} & \ustat{59.39}{0.15} & \bstat{73.73}{0.18} & \ustat{80.23}{0.15} & \stat{6.88}{0.11} & 20.21 & \ustat{52.39}{0.16} & \bstat{67.83}{0.13} & \ustat{73.42}{0.17} & \ustat{6.23}{0.11} & 12.98 \\
    GiantMed-MA & \stat{56.63}{0.13} & \stat{71.46}{0.15} & \stat{78.48}{0.11} & \stat{7.19}{0.04} & 19.99 & \stat{50.69}{0.12} & \stat{65.73}{0.18} & \stat{72.57}{0.14} & \stat{6.58}{0.06} & 12.02 \\
    \rowcolor{OursBlue}\textbf{MedDR-MA} & \bstat{60.05}{0.14} & \ustat{73.45}{0.18} & \bstat{81.24}{0.14} & \stat{6.85}{0.08} & 20.90 & \bstat{53.84}{0.17} & \ustat{67.75}{0.14} & \bstat{75.10}{0.14} & \stat{6.90}{0.06} & 13.34 \\
    \bottomrule
  \end{tabular}
\end{table*}

We evaluate MedDR through the following research questions:
\begin{itemize}[leftmargin=*,nosep]
\item \textbf{RQ1:} Does MedDR improve recommendation accuracy and safety consistently across different base recommenders?
\item \textbf{RQ2:} How does each component contribute to the overall performance?
\item \textbf{RQ3:} Does PNS estimation achieve a favorable trade-off between effectiveness and efficiency?
\item \textbf{RQ4:} Does MedDR improve decisions for boundary medications?
\item \textbf{RQ5:} How does the evidence acquired by MedDR improve boundary-medication decisions?
\end{itemize}

\begin{table*}[ht]
  \centering
  \caption{Ablation study of MedDR on MIMIC-III and MIMIC-IV with SafeDrug and MedAlign as base recommenders.}
  \vspace{-5pt}
  \label{tab:ablation}
    \setlength{\tabcolsep}{6.5pt}
  \begin{tabular}{llcccc!{\vrule width 0.55pt}cccc}
    \toprule
    \multirow{2}{*}{Base Model}
    & \multirow{2}{*}{Variant}
    & \multicolumn{4}{c}{MIMIC-III}
    & \multicolumn{4}{c}{MIMIC-IV} \\
    \cmidrule(lr){3-6}\cmidrule(lr){7-10}

    &
    & Jaccard$\uparrow$
    & F1$\uparrow$
    & PRAUC$\uparrow$
    & DDI$\downarrow$
    & Jaccard$\uparrow$
    & F1$\uparrow$
    & PRAUC$\uparrow$
    & DDI$\downarrow$ \\
    \midrule

    \multirow{4}{*}{SafeDrug}
    & w/o Multi-round Exploration
    & 54.38 & 68.12 & 76.41 & 5.61
    & 49.79 & 64.97 & 68.07 & 4.69 \\

    & w/o Global Reward
    & 54.94 & 68.70 & 76.74 & 5.58
    & 50.48 & 65.18 & 68.54 & 4.71 \\

    & w/o PNS Reward
    & 55.73 & 70.01 & 77.58 & 5.57
    & 51.02 & 66.40 & 69.66 & 4.68 \\

    \rowcolor{OursBlue}
    \cellcolor{white}
    & \textbf{MedDR}
    & \textbf{56.47}
    & \textbf{70.53}
    & \textbf{77.67}
    & \textbf{5.55}
    & \textbf{51.67}
    & \textbf{66.92}
    & \textbf{70.30}
    & \textbf{4.65} \\

    \midrule

    \multirow{4}{*}{MedAlign}
    & w/o Multi-round Exploration
    & 57.42 & 71.59 & 78.77 & 6.89
    & 51.19 & 66.22 & 72.94 & 6.91 \\

    & w/o Global Reward
    & 58.47 & 72.02 & 79.52 & 6.92
    & 52.16 & 66.51 & 73.60 & \textbf{6.87} \\

    & w/o PNS Reward
    & 59.18 & 73.32 & 80.88 & 6.90
    & 52.94 & 67.67 & 74.65 & 6.91 \\

    \rowcolor{OursBlue}
    \cellcolor{white}
    & \textbf{MedDR}
    & \textbf{60.05}
    & \textbf{73.45}
    & \textbf{81.24}
    & \textbf{6.85}
    & \textbf{53.84}
    & \textbf{67.75}
    & \textbf{75.10}
    & 6.90 \\

    \bottomrule
  \end{tabular}
  \vspace{-5pt}
\end{table*}

\begin{table}[t]
\centering
\caption{Performance of different
PNS estimation methods.}
\label{tab:pns_estimators}
\small
\resizebox{\linewidth}{!}{
\begin{tabular}{lcccc}
\toprule
Methods
& Jaccard$\uparrow$
& F1$\uparrow$
& PRAUC$\uparrow$
& DDI$\downarrow$ \\
\midrule

\rowcolor{gray!20}
\multicolumn{5}{c}{\textbf{SafeDrug}} \\

Evidence Removal
& $56.47$
& $70.53$
& $77.67$
& $5.55$ \\

Step Replace-TOX
& $56.56$
& $70.69$
& $77.90$
& $\mathbf{5.54}$ \\

Improve
& $+0.16\%$
& $+0.23\%$
& $+0.30\%$
& $+0.18\%$ \\

Step Replace-RM
& $\mathbf{56.72}$
& $\mathbf{70.83}$
& $\mathbf{77.95}$
& $\mathbf{5.54}$ \\

Improve
& $+0.44\%$
& $+0.43\%$
& $+0.36\%$
& $+0.18\%$ \\

\midrule

\rowcolor{gray!20}
\multicolumn{5}{c}{\textbf{MedAlign}} \\

Evidence Removal
& $60.05$
& $73.45$
& $81.24$
& $6.85$ \\

Step Replace-TOX
& $60.08$
& $73.55$
& $\mathbf{81.29}$
& $\mathbf{6.84}$ \\

Improve
& $+0.05\%$
& $+0.14\%$
& $+0.06\%$
& $+0.15\%$ \\

Step Replace-RM
& $\mathbf{60.24}$
& $\mathbf{73.57}$
& $81.25$
& $6.85$ \\

Improve
& $+0.32\%$
& $+0.16\%$
& $+0.01\%$
& $0.00\%$ \\

\bottomrule
\end{tabular}
}
\vspace{-10pt}
\end{table}

\subsection{Experimental Settings}

\textbf{Datasets.}
We conduct experiments on MIMIC-III~\cite{johnson2016mimic} and MIMIC-IV~\cite{johnson2023mimic}, two de-identified longitudinal EHR datasets. Following prior work~\cite{ijcai2021p514,lv2026awaken}, we retain patients with at least two visits, represent diagnoses and procedures by their ICD codes, and map medications to ATC level-3 codes, yielding a shared vocabulary of 131 medications. After preprocessing, MIMIC-III contains 15,031 visits from 6,350 patients and MIMIC-IV contains 163,877 visits from 61,264 patients. We construct the DDI matrix \(A_{\mathrm{DDI}}\) by mapping drug pairs from 40 interaction types in DrugBank~\cite{wishart2018drugbank} to ATC-3 codes. We use the same matrix to enforce DDI constraints and compute the DDI rate. We hold out a fixed \(1/6\) of patients for testing and split the remaining \(5/6\) into five patient-disjoint folds (\(2/3\) train, \(1/6\) validation per fold; Table~\ref{tab:dataset_statistics}), retrieving similar patients only from each fold's training set.

\noindent
\textbf{Evaluation metrics.}
Following prior medication-recommendation studies~\cite{ijcai2021p514,lv2026awaken}, we evaluate the five fold-trained models on the fixed test set and report the mean and standard deviation. We evaluate model performance using Jaccard Similarity (Jaccard), average F1 score (F1), area under the precision--recall curve (PRAUC), drug--drug interaction rate (DDI), and the average number of recommended medications (\#Med.). These metrics measure recommendation accuracy, ranking quality, medication safety, and agreement with real-world sizes of medication sets.

\noindent
\textbf{Baselines.}
We compare MedDR with four categories of methods.
(1) \emph{Machine learning methods}, which are instance-based multi-label classifiers:
LR~\cite{cheng2009combining} and
ECC~\cite{read2011classifier}.
(2) \emph{Deep learning methods}, which encode patient records with neural networks and, in several cases, exploit longitudinal histories, DDI knowledge, or molecular structures:
RETAIN~\cite{3157382.3157490},
LEAP~\cite{10.1145/3097983.3098109},
MICRON~\cite{yang2021change},
GAMENet~\cite{10.1609/aaai.v33i01.33011126},
VITA~\cite{kim2024vita},
SafeDrug~\cite{ijcai2021p514},
MoleRec~\cite{10.1145/3543507.3583872},
DEPOT~\cite{zhao2024enhancing}, and
MedAlign~\cite{10.1145/3746027.3755265}.
They range from attention-based sequence models (RETAIN, VITA) to DDI-aware (GAMENet, SafeDrug) and molecule-aware (SafeDrug, MoleRec) recommenders.
(3) \emph{LLM-only methods}, which output the medication set directly: the general-purpose
Qwen3-8B~\cite{yang2025qwen3} and
LLaMA3.1-8B-Instruct~\cite{dubey2024llama}, the medically adapted
LLaMA3.1-Aloe-Beta-8B~\cite{garcia2025aloe}, and
FLAME~\cite{fan2026fine}, which adapts an LLM to list-wise medication generation through supervised and reinforcement fine-tuning.
(4) \emph{LLM-enhanced deep learning methods}, represented
by GiantMed~\cite{lv2026awaken}, which uses a base recommender to identify boundary medications and a frozen LLM to refine them with similar EHRs and DDI constraints.

\noindent
\textbf{Implementation details.}
We set the decision threshold to \(\delta=0.5\) and the boundary half-width to \(\varepsilon=0.2\), so medications whose base probabilities fall in \([0.3,0.7]\) are treated as boundary medications. The maximum number of question--retrieval rounds is \(L=5\), the number of retrieved similar patients is \(K=3\), the GRPO group size is \(G=8\), and the clipping coefficient is \(\epsilon_c=0.2\). PNS is estimated with \(K_{\mathrm{pns}}=10\) Reporter samples, and we set \(\lambda_{\mathrm{ddi}}=\beta=1.0\) and \(\epsilon_0=10^{-8}\). The Planner, Questioner, and Reporter use Qwen3-8B as the LLM backbone, while the Retriever uses GPT-5.5\footnote{\url{https://openai.com/index/introducing-gpt-5-5}} to search open-world medical sources and synthesize question-relevant evidence.

The Questioner samples with a temperature of \(0.7\) to support trajectory exploration, and the Reporter uses the same temperature when drawing the \(K_{\mathrm{pns}}\) samples; in all other cases, the Planner and Reporter use greedy decoding. Only the Questioner is trained, using Low-Rank Adaptation (LoRA)~\cite{hu2022lora} with a rank of \(32\) and a batch size of \(8\); the Planner, Retriever, and Reporter remain frozen. The base recommenders are trained with Adam, an embedding dimension of \(64\), and a batch size of \(32\). All experiments are conducted on eight NVIDIA A800 80GB GPUs.

\subsection{Overall Performance Comparison (RQ1)}

We evaluate MedDR with SafeDrug, MoleRec, DEPOT, and MedAlign as base recommenders, denoted by the suffixes \textsc{SD}, \textsc{MR}, \textsc{DP}, and \textsc{MA}, respectively. PRAUC is not reported for LLM-only baselines because they output binary medication decisions rather than continuous probability.
Table~\ref{tab:overall_performance} reports the overall results.
Machine Learning and Deep Learning models provide stronger and more stable predictions than direct LLM baselines, which tend to over-recommend due to their limited fine-grained control over a fixed medication vocabulary.
GiantMed improves these recommenders by restricting LLM reasoning to uncertain boundary medications instead of regenerating the entire prescription.
MedDR consistently improves the accuracy metrics while generally maintaining competitive DDI rates.  These gains arise from proactive multi-round evidence acquisition and PNS-guided step-wise supervision, which encourage the Questioner to acquire patient-specific, decision-changing evidence rather than merely semantically relevant information.

\begin{figure}[t!]
\centering

\begin{minipage}[t]{0.48\columnwidth}
    \vspace{0pt}
    \centering
    \includegraphics[width=\linewidth]
      {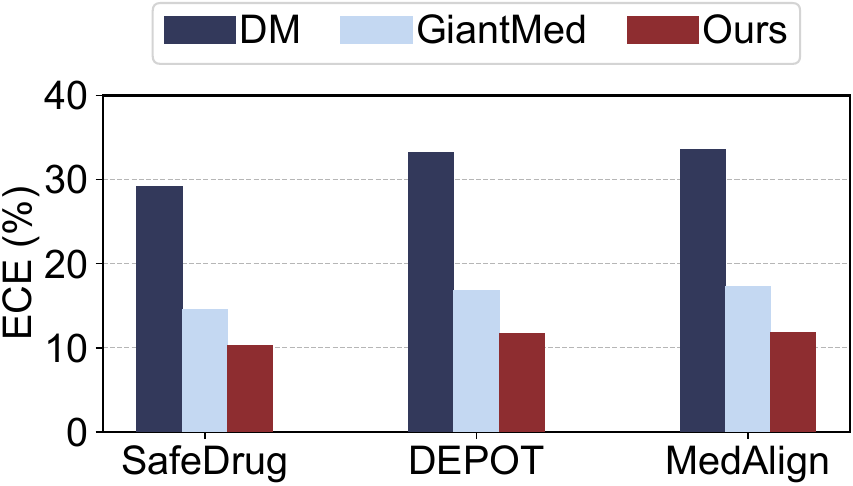}
    \par\vspace{2pt}
    (a) ECE $\downarrow$
\end{minipage}
\hfill
\begin{minipage}[t]{0.48\columnwidth}
    \vspace{0pt}
    \centering
    \includegraphics[width=\linewidth]
      {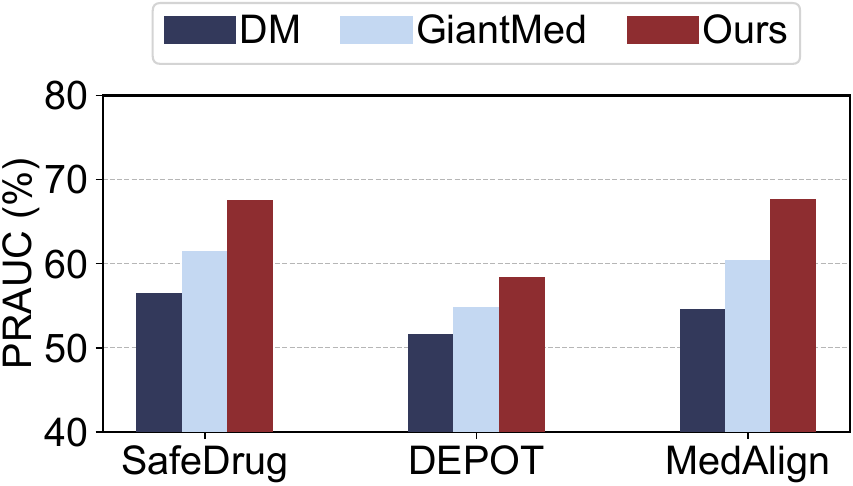}
    \par\vspace{2pt}
    (b) PRAUC $\uparrow$
\end{minipage}

\caption{Performance on boundary medications.}
\label{fig:uncertain_drug_analysis}
\vspace{-15pt}
\end{figure}

\begin{figure*}[ht]
  \centering
  \includegraphics[width=.985\textwidth]{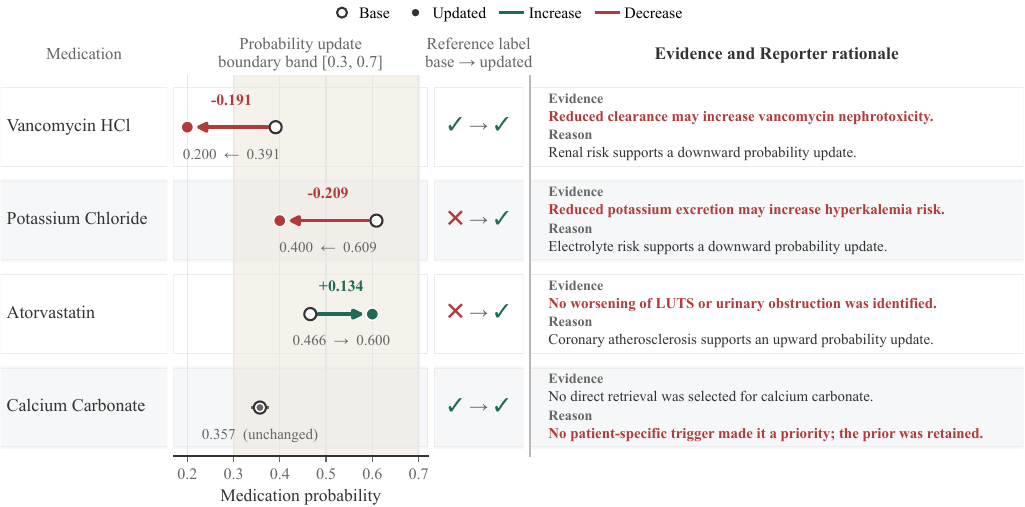}
  \vspace{-10pt}
  \caption{Case study of evidence-grounded refinement of boundary medications. The left shows Reporter probability updates and label changes, while the right presents the supporting evidence and rationale.}
  \vspace{-10pt}
  \label{fig:rq6_case_study}
\end{figure*}

\subsection{Ablation Study (RQ2)}

Table~\ref{tab:ablation} evaluates the contributions of multi-round exploration, the global outcome reward, and the PNS-based process reward. Removing multi-round exploration causes the largest degradation, confirming that iterative evidence acquisition is critical for resolving uncertain medication decisions. The global reward provides trajectory-level supervision based on final prescription quality, while the PNS reward supplies complementary step-wise credit by measuring the contribution of each question.

\subsection{Efficiency of the PNS Estimator (RQ3)}
\label{exp:efficiency}
As described in Subsection~\ref{method:pnsReward}, we construct counterfactual steps using personalization removal (RM) and toxic-objective replacement (TOX). The exact PNS estimator applies these interventions at each step and regenerates the subsequent suffix, requiring \(O(L^2)\) Questioner--Retriever calls. To reduce this cost, we remove \(e_r\) from the completed evidence memory \(\mathcal E_L\) and re-run only the Reporter, reducing the complexity to \(O(L)\). As shown in Table~\ref{tab:pns_estimators}, this approximation achieves performance close to full suffix regeneration and is therefore used in all experiments.

\vspace{-10pt}
\subsection{Analysis of Boundary Medications (RQ4)}

Since MedDR only refines medications in the boundary set, we further evaluate its performance on these uncertain candidates. Figure~\ref{fig:uncertain_drug_analysis} reports Expected Calibration Error (ECE)~\cite{guo2017calibration} and PRAUC on MIMIC-III, measuring probability calibration and discrimination, respectively. Across SafeDrug, DEPOT, and MedAlign, MedDR consistently achieves lower ECE and higher PRAUC than both the corresponding base recommenders and GiantMed, demonstrating that it produces better-calibrated and more discriminative predictions for boundary medications.

\subsection{Case Study (RQ5)}
\label{subsec:case_study}
We examine how Planner-guided evidence acquisition refines boundary-medication decisions for a patient with urinary obstruction and acute cystitis. As shown in Figure~\ref{fig:rq6_case_study}, each probability update is linked to the retrieved evidence and relevant EHR or DDI context, with decision-effective spans highlighted in red. The Reporter decreases the probabilities of Vancomycin HCl and Potassium Chloride, increases Atorvastatin, and preserves Calcium Carbonate when evidence is insufficient. At $\delta=0.5$, two incorrect decisions are corrected while two correct decisions are retained. Additional case details are provided in Appendix~\ref{app:case}.

\section{Conclusion}
We present MedDR, a proactive deep-research framework for personalized medication recommendation. MedDR identifies uncertain boundary medications, constructs patient-specific research objectives, acquires decision-oriented evidence through multi-round exploration, and refines medication decisions under DDI constraints. The Questioner is optimized using both trajectory-level outcome feedback and PNS-guided step-wise supervision. Experiments on MIMIC-III and MIMIC-IV demonstrate consistent improvements across different base recommenders and LLM backbones, showing the effectiveness of focused evidence acquisition for uncertain medication decisions.

\vspace{-10pt}
\section{Limitations and Ethical Considerations}

MedDR optimizes only the Questioner, so its performance still depends on the quality of the retrieved evidence; incomplete or noisy evidence may lead to inaccurate probability updates. Our evaluation uses historical prescriptions in MIMIC as reference labels, and MedDR is a research prototype that should not be used for prescribing without clinician oversight. This study uses credentialed-access, de-identified EHR benchmarks and does not collect, process, or disclose identifiable patient information. The Retriever (GPT-5.5) receives only the question generated by the Questioner; no raw EHR records, identifiers, or dates are transmitted.

\vspace{-10pt}
\section{Generative AI Usage}
Generative AI was used to assist literature exploration and organization during the research process. In the experiments, generative AI models constitute core components of the proposed framework, including the Planner, Questioner, Retriever, and Reporter. During manuscript preparation, generative AI was also used to identify typographical and grammatical errors. All research decisions, experiments, analyses, and final manuscript content were produced and verified by the human authors.

\section*{Acknowledgments}
H. Li was supported by the Shanghai General AI Foundation Models Program (No. 2025SHZDZX026D35), the Beijing Major Science and Technology Project (No. Z251100008425006), the Beijing Natural Science Foundation (No. L257007), and the CCF-Kuaishou Large Model Explorer Fund (No. CCF-KuaiShou 2026018). X. Li was supported by the Shanghai Artificial Intelligence Laboratory AI4S Climber Initiative (No. 2026PJPDZ26D001).

\bibliographystyle{ACM-Reference-Format}
\bibliography{main}

\appendix
\section*{Appendix}
\section{Identifiability of PNS in Proactive Research}
\label{app:pns_counterfactuals}
Consistent with previous notations, we use $s_r=(q_r,e_r)$ to denote the original question-evidence pair, and use $\tilde{s}_r^c=(\tilde{q}_r^c,\tilde{e}_r^c)$ to denote the intervened question-evidence pair. And the intervened trajectory is $\tilde{\tau}_r^c=(s_1,\ldots,s_{r-1},\tilde{s}_r^c,\tilde{s}_{r+1}^c,\ldots,\tilde{s}_{L_i}^c)$. Under Assumption~\ref{ass:pns_monotonicity}, we need to prove the identification equation:
\begin{equation}
\mathrm{PNS}_{r,j}
=
S_{j}(\mathcal{E}_{L_i})-S_{j}(\tilde{\mathcal{E}}_{L_i}^r).
\end{equation}
Where $S_{j}(\cdot)$ is defined in Theorem ~\ref{thm:pns_identification}.
\begin{proof}
For brevity, let \(B=Y_{r,j}(\mathcal{E}_{L_i})\) and \(C=Y_{r,j}(\tilde{\mathcal{E}}_{L_i}^r)\). The joint counterfactual probability can be decomposed as
\begin{equation}
\text{Pr}(B=1,C=0\mid \mathcal{C}_{i,t})
=\text{Pr}(B=1\mid \mathcal{C}_{i,t})-\text{Pr}(B=1,C=1\mid \mathcal{C}_{i,t}).
\end{equation}
By Assumption~1, %
we have \(C\leq B\). Therefore, the event \(\{C=1\}\) is a subset of the event \(\{B=1\}\), and thus
\begin{equation}
\text{Pr}(B=1,C=1\mid \mathcal{C}_{i,t}, \mathcal{E}_{r-1})=\text{Pr}(C=1\mid \mathcal{C}_{i,t}, \mathcal{E}_{r-1}).
\end{equation}
Substituting this equality into the previous decomposition gives
\begin{equation}
\begin{aligned}
\mathrm{PNS}_{r,j}
&=\text{Pr}(Y_{j}(\mathcal{E}_{L_i})=1\mid \mathcal{C}_{i,t})\\
&\quad -\text{Pr}(Y_{j}(\tilde{\mathcal{E}}_{L_i}^r)=1\mid \mathcal{C}_{i,t})\\
&=S_{j}(\mathcal{E}_{L_i})-S_{j}(\tilde{\mathcal{E}}_{L_i}^r).
\end{aligned}
\end{equation}
where the last equality holds under conditional exogeneity (unconfoundedness), which holds naturally in our setting, guaranteeing $\text{Pr}(Y_j(\mathcal{E}')=1 \mid \mathcal{C}_{i,t}) = \text{Pr}(Y_j=1 \mid \text{do}(\mathcal{E}=\mathcal{E}'), \mathcal{C}_{i,t}) = S_{j}(\mathcal{E}')$.
This completes the proof.
\end{proof}

\section{Details of Datasets}
Table~\ref{tab:dataset_statistics} reports the statistics of both datasets after preprocessing. MIMIC-IV is roughly ten times larger than MIMIC-III in both visits and patients, and its procedure vocabulary is about eight times larger, whereas the two datasets share the same 131 medication codes. Visits in MIMIC-III are denser, with more diagnoses, procedures, and medications per visit on average (10.23, 3.82, and 11.44 versus 8.23, 2.36, and 6.51). The DDI rates of the recorded prescriptions are 8.15\% and 7.93\%, respectively, which provide a reference point for the DDI rates reported in Table~\ref{tab:overall_performance}.

\begin{table}[h]
  \centering
  \caption{Statistics of the datasets used in our experiments.}
  \label{tab:dataset_statistics}
  \setlength{\tabcolsep}{6.5pt}
  \renewcommand{\arraystretch}{1.08}
  \footnotesize
  \resizebox{\columnwidth}{!}{%
  \begin{tabular}{@{}l|cc@{}}
    \toprule
    \textbf{Dataset} & \textbf{MIMIC-III} & \textbf{MIMIC-IV} \\
    \midrule
    \# Visits / Patients & 15,031 / 6,350 & 163,877 / 61,264 \\
    \# Diagnosis / Procedure Codes & 1,903 / 1,409 & 2,000 / 11,056 \\
    \# Medication Codes & 131 & 131 \\
    \midrule
    Avg./Max Visits per Patient & 2.3671 / 29 & 2.6749 / 70 \\
    Avg./Max Diagnoses per Visit & 10.2266 / 127 & 8.2343 / 270 \\
    Avg./Max Procedures per Visit & 3.8244 / 50 & 2.3579 / 95 \\
    Avg./Max Medications per Visit & 11.4361 / 65 & 6.5055 / 72 \\
    DDI Rate & 0.0815 & 0.0793 \\
    \bottomrule
  \end{tabular}%
  }
\end{table}

\section{Boundary-Medication Statistics}
\label{app:boundary_statistics}

Given the decision threshold $\delta$ and boundary width $\epsilon$, a
medication is treated as a \emph{boundary medication} when its probability
from the frozen deep recommender lies in
$[\delta-\epsilon,\delta+\epsilon]$. Under the default setting
$\delta=0.5$ and $\epsilon=0.2$, this interval is $[0.3,0.7]$. These
medications are routed to the personalized evidence-exploration pipeline
because the base recommender does not assign them a confident positive or
negative decision. Table~\ref{tab:boundary_statistics} reports the average
number of boundary medications per visit and the percentage of boundary
medication instances included in the reference medication set.

\begin{table}[t]
  \centering
  \caption{Boundary-medication statistics.}
  \label{tab:boundary_statistics}
  \begin{tabular}{@{}llcc@{}}
    \toprule
    Dataset & Deep Model & \makecell{Boundary\\per Visit}
            & \makecell{Positive\\Boundary (\%)} \\
    \midrule
    MIMIC-III & SafeDrug & 8.52 & 35.19 \\
              & MoleRec  & 7.39 & 28.09 \\
              & DEPOT    & 7.61 & 30.63 \\
              & MedAlign & 7.89 & 31.14 \\
    \midrule
    MIMIC-IV  & SafeDrug & 8.17 & 44.92 \\
              & MoleRec  & 7.65 & 40.30 \\
              & DEPOT    & 6.34 & 37.46 \\
              & MedAlign & 6.59 & 36.73 \\
    \bottomrule
  \end{tabular}
\end{table}

\section{Generalization across LLM Backbones}

\begin{table}[t!]
  \centering
  \caption{Results with different LLM backbones on MIMIC-III (\%).
  The best result in each column is shown in \textbf{bold}.}
  \label{tab:backbones}

  \setlength{\aboverulesep}{0pt}
  \setlength{\belowrulesep}{0pt}

  \begin{tabular}{lcccc}
    \toprule
    Method
    & Jaccard$\uparrow$
    & F1$\uparrow$
    & PRAUC$\uparrow$
    & DDI$\downarrow$ \\
    \midrule

    \rowcolor{GroupGray}
    \multicolumn{5}{c}{\groupname{LLaMA3.1}} \\

    GiantMed-SD
    & \stat{52.18}{0.15}
    & \stat{67.25}{0.12}
    & \stat{74.73}{0.19}
    & \stat{7.05}{0.04} \\

    \rowcolor{OursBlue}
    Ours-SD
    & \stat{54.14}{0.13}
    & \stat{69.85}{0.18}
    & \stat{77.34}{0.14}
    & \bstat{5.67}{0.05} \\

    GiantMed-MA
    & \stat{54.98}{0.16}
    & \stat{69.89}{0.19}
    & \stat{75.38}{0.12}
    & \stat{7.32}{0.07} \\

    \rowcolor{OursBlue}
    Ours-MA
    & \bstat{56.46}{0.17}
    & \bstat{71.64}{0.16}
    & \bstat{77.90}{0.15}
    & \stat{6.77}{0.06} \\

    \midrule

    \rowcolor{GroupGray}
    \multicolumn{5}{c}{\groupname{Aloe-Beta}} \\

    GiantMed-SD
    & \stat{51.63}{0.18}
    & \stat{67.67}{0.13}
    & \stat{74.40}{0.16}
    & \stat{6.94}{0.11} \\

    \rowcolor{OursBlue}
    Ours-SD
    & \stat{54.33}{0.12}
    & \stat{70.33}{0.13}
    & \stat{77.09}{0.12}
    & \bstat{6.45}{0.07} \\

    GiantMed-MA
    & \stat{55.08}{0.14}
    & \stat{69.93}{0.11}
    & \stat{75.59}{0.18}
    & \stat{7.26}{0.03} \\

    \rowcolor{OursBlue}
    Ours-MA
    & \bstat{58.10}{0.17}
    & \bstat{72.50}{0.17}
    & \bstat{78.98}{0.16}
    & \stat{7.10}{0.05} \\

    \bottomrule
  \end{tabular}
\end{table}
We replace the default Questioner backbone with LLaMA3.1 and the medically adapted Aloe-Beta while keeping the base recommender and other components fixed. As shown in Table~\ref{tab:backbones}, MedDR outperforms GiantMed in Jaccard, F1, and PRAUC for every combination of Questioner backbone and base recommender tested on MIMIC-III.

\section{Hyperparameter Sensitivity}
\label{app:parameter_sensitivity}

We examine the sensitivity of our method to the number of
evidence-exploration rounds $L$, the GRPO group size $G$, the number
of retrieved similar EHRs $K$, and the boundary width $\epsilon$.
All experiments are conducted on MIMIC-III with MedAlign as the base
recommender.

\begin{figure}[t]
    \centering

    \begin{minipage}[t]{0.48\columnwidth}
        \vspace{0pt}
        \centering
        \includegraphics[width=\linewidth]
          {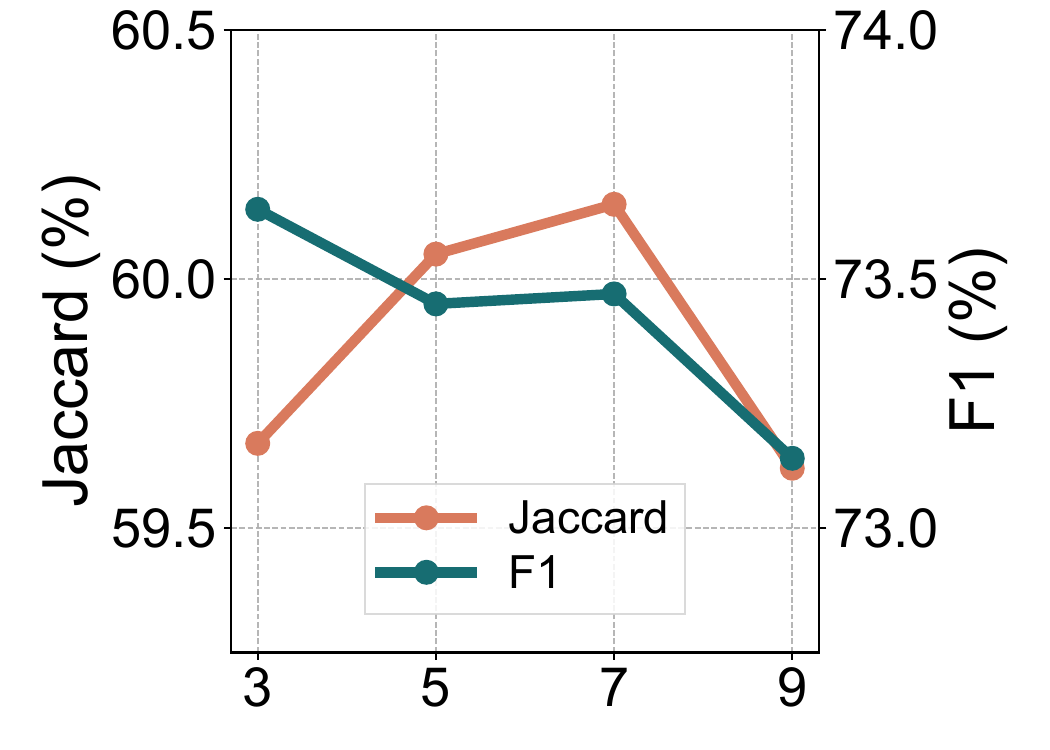}
        \par\vspace{1pt}
        {\small (a) Retrieval Steps $L$}
    \end{minipage}
    \hfill
    \begin{minipage}[t]{0.48\columnwidth}
        \vspace{0pt}
        \centering
        \includegraphics[width=\linewidth]
          {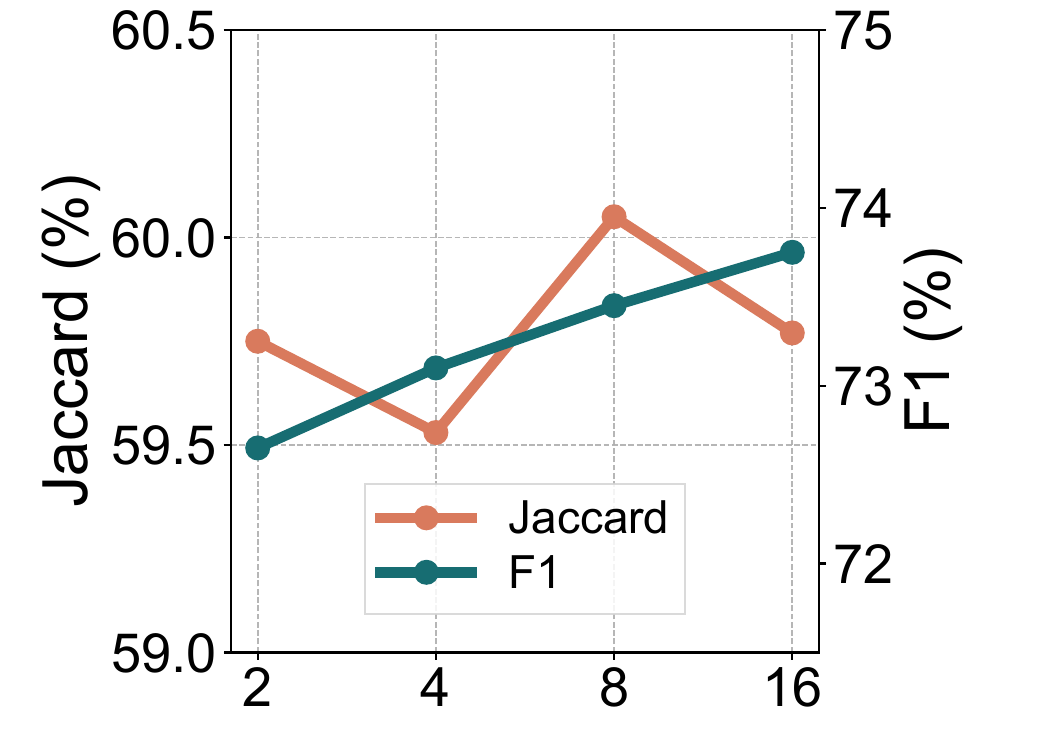}
        \par\vspace{1pt}
        {\small (b) GRPO Group Size $G$}
    \end{minipage}

    \par\medskip

    \begin{minipage}[t]{0.48\columnwidth}
        \vspace{0pt}
        \centering
        \includegraphics[width=\linewidth]
          {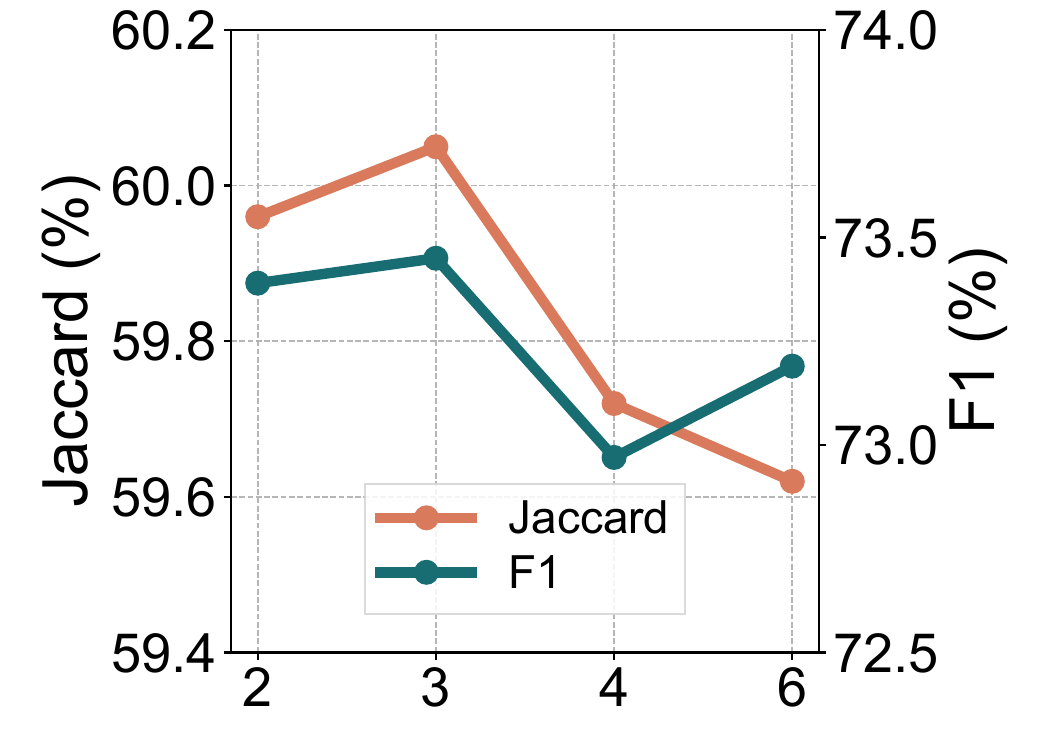}
        \par\vspace{1pt}
        {\small (c) Similar EHRs $K$}
    \end{minipage}
    \hfill
    \begin{minipage}[t]{0.48\columnwidth}
        \vspace{0pt}
        \centering
        \includegraphics[width=\linewidth]
          {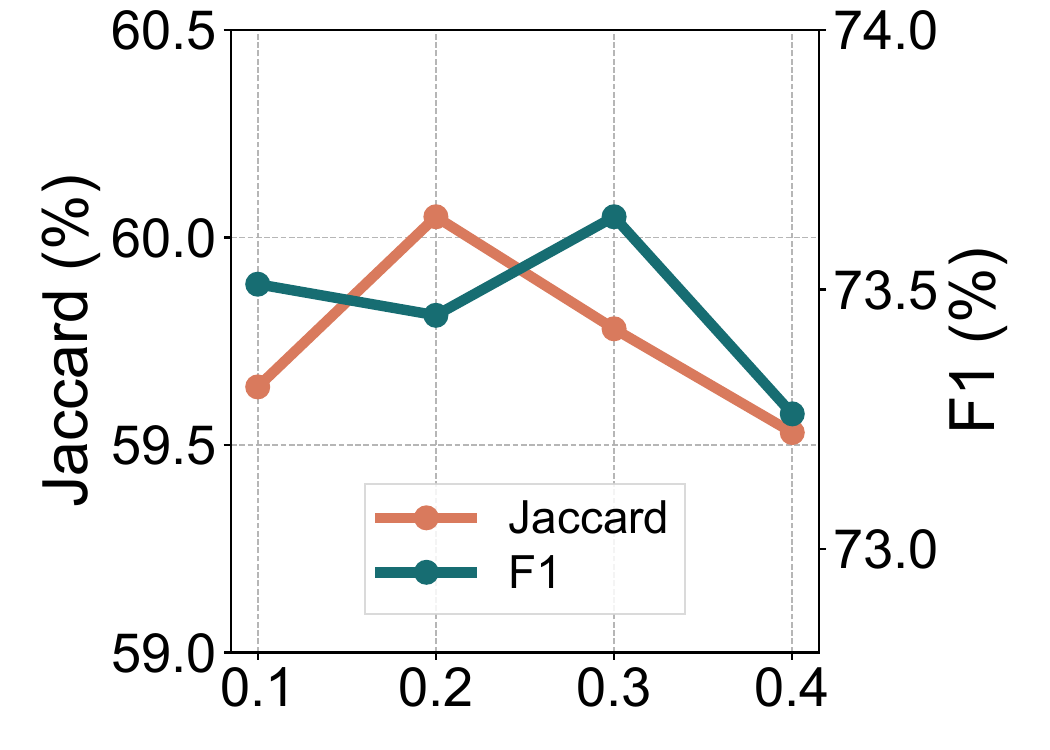}
        \par\vspace{1pt}
        {\small (d) Boundary Width $\epsilon$}
    \end{minipage}

    \caption{Parameter sensitivity on MIMIC-III with MedAlign as the
    base recommender. The default settings are $L=5$, $G=8$, $K=3$,
    and $\epsilon=0.2$.}
    \label{fig:parameter_sensitivity}
\end{figure}

As $L$ increases, Jaccard initially rises and then falls, while F1 declines slightly overall. Increasing the GRPO group size $G$ steadily improves F1, whereas Jaccard fluctuates and peaks at an intermediate group size.

Both metrics peak with a small set of similar EHRs. As $K$ increases further, Jaccard declines, while F1 drops and then partially recovers. Jaccard peaks at a smaller $\epsilon$ than F1, and both metrics decline as the boundary widens further.

\section{Case Details and Prompts}
\label{app:case}

This appendix provides the background of the case analyzed in Section~\ref{subsec:case_study} (Fig.~\ref{fig:rq6_case_study}). The test visit contains acute cystitis, benign prostatic hypertrophy with urinary obstruction and lower urinary tract symptoms (LUTS), urinary retention, blood-loss anemia, coronary atherosclerosis, and a recent gastroscopy. In the patient's previous visit, benign prostatic hypertrophy was recorded without urinary obstruction, and acute cystitis was absent. From these contrasts, the Planner derives two research objectives: (O1) whether the new obstructive urinary state changes renal-clearance or electrolyte-handling considerations for Vancomycin HCl and Potassium Chloride, and (O2) whether Atorvastatin remains relevant to the coronary context without worsening urinary symptoms. No objective targets Calcium Carbonate, so its base probability is retained. The Questioner prompt instructs the model to select one unresolved objective per round, write a single standalone question that carries the necessary patient context, avoid repeating answered questions, and never request or state a prescribing decision. All prompts and the complete trace of this case are available in our repository.

\end{document}